\documentclass[10pt,twocolumn,letterpaper]{article}

\usepackage[pagenumbers]{cvpr} % arXiv version

\usepackage{amsmath}
\usepackage{amssymb}
\usepackage{booktabs}
\usepackage{multirow}
\usepackage{colortbl}  % row ground of the rows of \method in tabs/sota.tex (since 2026-11-17 09:24 UTC, author: "表 1 用 D")
\usepackage{graphicx}
\usepackage{xspace}
\usepackage{tikz}
\usetikzlibrary{arrows.meta,calc,positioning}

\newcommand{\method}{LoRATv3\xspace}
\newcommand{\lasotext}{LaSOT$_\text{ext}$\xspace}
\definecolor{cvprblue}{rgb}{0.21,0.49,0.74}
\usepackage[pagebackref,breaklinks,colorlinks,allcolors=cvprblue]{hyperref}

\newcommand*{\affaddr}[1]{#1} % No op here. Customize it for different styles.
\newcommand*{\affmark}[1][*]{\textsuperscript{#1}}

\makeatletter
\def\thanks#1{\protected@xdef\@thanks{\@thanks\protect\footnotetext{#1}}}
\makeatother

\def\confName{CVPR}
\def\confYear{2027}

\title{LoRATv3: Foveated Search and Low-Cost Relocation\\in Frame-Wise Causal Trackers}

\author{
Liting Lin\affmark[1],
Zhipeng Zhang\affmark[2],
Yuqing Huang\affmark[3],
Yong Xu\affmark[4],
Haibin Ling\affmark[5,$\ast$]\\
\affaddr{\affmark[1]University of Limerick}\quad
\affaddr{\affmark[2]Shanghai Jiao Tong University}\quad
\affaddr{\affmark[3]Nanyang Technological University}\\
\affaddr{\affmark[4]South China University of Technology}\quad
\affaddr{\affmark[5]Westlake University}\\
{\tt\small lt.lin@outlook.com, linghaibin@westlake.edu.cn}
}

\begin{document}
\thanks{$\ast$ Corresponding author}
\maketitle
\begin{abstract}
In real-world applications, visual trackers often struggle under fast motion, full occlusion, and out-of-view, when the target lies outside their local search region.
In this paper, we introduce \method, a one-stream tracker built on LoRATv2 that addresses this limitation with two designs.
First, we propose a foveated search region, which samples its center densely and its periphery progressively more sparsely.
With the same number of tokens and the same sampling density at the center, it covers four times the area of a uniform search region, allowing \method to track fast-moving targets.
As this design encodes the positional prior in the input, \method removes the Hanning window penalty.
Second, we introduce a presence head, which decouples the prediction of target presence from localization, making its presence score a reliable signal for relocation.
A low presence score triggers relocation on a second foveated search region around the last confident bounding box at a low additional cost.
\method-B224 improves the SUC of LoRATv2-B224 from 72.0\% to 74.7\% on LaSOT and from 39.1\% to 42.1\% on VastTrack, running at 591\,fps with 25.2\,G MACs.
\method-L378 improves the SUC of LoRATv2-L378 from 76.1\% to 76.9\% on LaSOT and from 44.2\% to 48.7\% on VastTrack, running at 215\,fps with 279.4\,G MACs.
With relocation, \method-B224+ and \method-L378+ achieve 76.1\% and 78.1\% on LaSOT. 
The code is available at \url{https://github.com/LitingLin/LoRATv3}.
\end{abstract}

\section{Introduction}
\label{sec:intro}

\begin{figure}[t]
\centering
\input{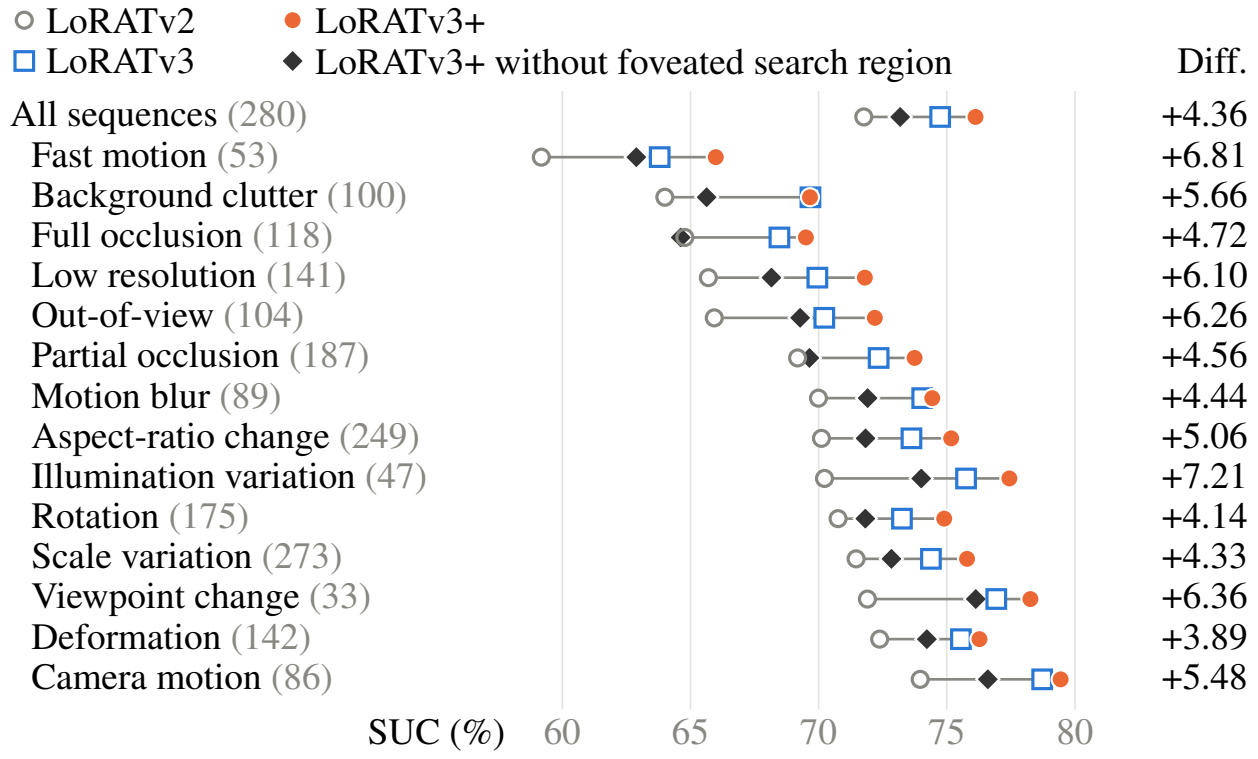}
\caption{SUC per challenge attribute on LaSOT (number of sequences in parentheses) for LoRATv2 with the window penalty, evaluated from its released weights as in row 1 of \cref{tab:ladder}, for \method, for \method{}+ (with relocation), and for \method{}+ with the foveated search region replaced by a uniform one, all in the B-224 variant.
Attributes are sorted by the SUC of LoRATv2.}
\label{fig:profile}
\end{figure}
\begin{figure*}[t]
\centering
\input{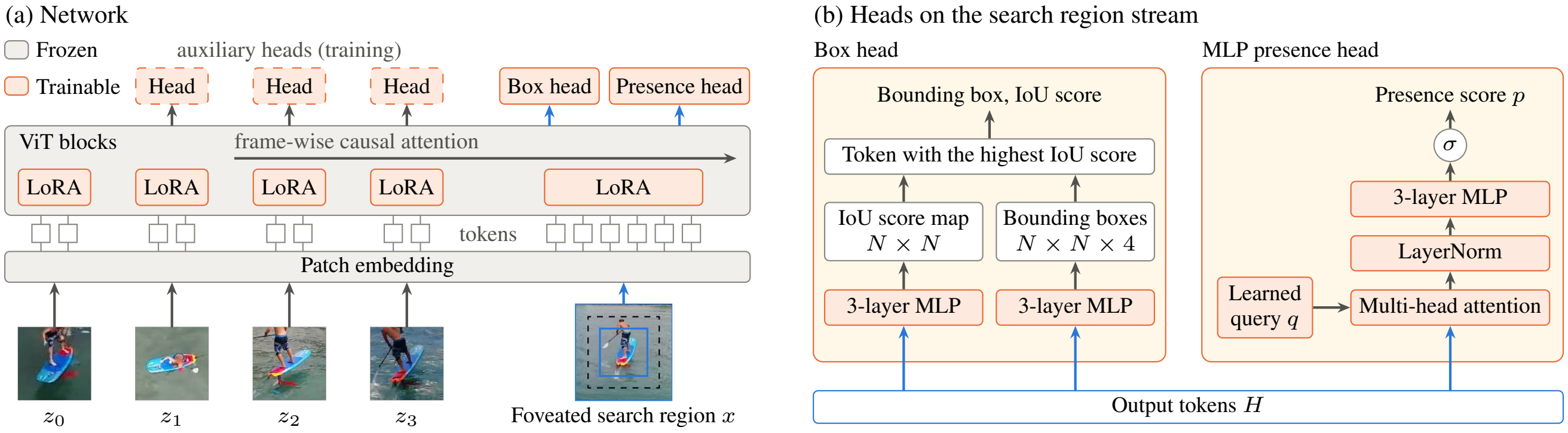}
\caption{Architecture of \method.
(a) The five streams are divided into patches and projected to tokens by the frozen patch embedding; the marks on the foveated search region $x$ are those of \cref{fig:region}(c).
The frozen ViT blocks process the tokens under frame-wise causal attention, each stream with its own LoRA modules.
(b) The two heads on the normalized output tokens $H$ of the search region stream.
The box head uses two three-layer MLPs to predict an IoU score and a bounding box for every token.
The MLP presence head pools $H$ with a learned query and predicts the presence score $p$ (\cref{eq:presence}).
The auxiliary heads have the same architecture as the box head.}
\label{fig:arch}
\end{figure*}

Visual object tracking is a fundamental task in computer vision, with applications such as video surveillance, robotics, and autonomous driving.
Given the bounding box of an arbitrary target in the first frame, a tracker localizes the target in every subsequent frame of the video.

In real-world applications, visual trackers often struggle when the target moves fast, becomes fully occluded, or leaves the view.
These failures share a common cause---the target lies outside the region in which the tracker searches.
Most visual trackers~\cite{kcf,siamfc} search for the target only in a \emph{local} search region around its previously predicted position, which keeps the computational cost low~\cite{focustrack}.
However, local search relies on the assumption that the position and the scale of the target change smoothly between frames~\cite{globaltrack}.
The assumption breaks down under abrupt motion or temporary target absence.

Intuitively, a tracker can handle abrupt motion and temporary target absence with two strategies.
First, a straightforward strategy for fast motion is to enlarge the search region.
Visual trackers commonly crop the search region around the previous bounding box and scale it to a fixed size~\cite{srdcf,siamfc,ostrack}, so the region is sampled at a uniform density; we refer to it as the \emph{uniform search region}.
However, enlarging a uniform search region requires more tokens to preserve localization accuracy, and the added computational cost conflicts with the real-time requirement of tracking.
Second, when the target is lost after full occlusion or out-of-view, a tracker can try to relocate it through certain strategies~\cite{dasiam,splt,ltmu}.
A difficulty in relocating the target is obtaining a reliable signal of when relocation is needed.

To address these two issues, we propose \method, which combines a foveated search region with a presence head whose score triggers relocation.
\method is built on LoRATv2~\cite{loratv2}, a one-stream Transformer tracker~\cite{ostrack,lorat} that processes the template and the search region jointly in a single Transformer backbone.
LoRATv2 introduces frame-wise causal attention with key-value (KV) caching.
The template is encoded only once, and its keys and values are cached and reused in subsequent frames, which avoids redundant computation.
With this design, LoRATv2 combines high accuracy with high speed.
As illustrated in \cref{fig:arch}(a), \method extends the token sequence of LoRATv2 to five streams: an initial template, three online templates, and the search region.
An auxiliary head is attached to each online-template stream during training to stabilize the optimization, so \method trains all streams in a single phase and avoids the two-phase progressive training of LoRATv2.

To enlarge the search region, \method adopts a foveated search region, inspired by human foveated vision~\cite{fovi}, in which the resolution peaks at the center of the field of view.
The foveated search region preserves the sampling density at its center and samples its periphery progressively more sparsely.
As a ViT linearly projects each non-overlapping patch to one token~\cite{vit}, the foveated search region changes its sampling density only at patch boundaries, so every token is projected from a patch sampled at a constant density, and the patch embedding of the ViT can remain unchanged.
In our configuration, the foveated search region covers four times the area of the uniform search region with the same number of tokens, which allows the tracker to follow fast-moving targets at the same computational cost.
The foveated search region also encodes the positional prior~\cite{ostrack} in the input itself.
As a result, \method no longer needs the Hanning window penalty~\cite{siamfc}.

Although the foveated search region enlarges the search region, the target can still move out of it under fast motion or reappear outside it after full occlusion or out-of-view.
In such cases, the tracker must relocate the target.
A reliable signal for relocation must indicate whether the target is present or absent, and learning this distinction requires negative samples, in which the target is absent from the search region.
However, learning target presence jointly with localization can lower tracking accuracy~\cite{stark}.
Siamese~\cite{siamfc} and Transformer trackers~\cite{stark,mixformer} are therefore commonly trained on positive samples only, which means the search region always contains the target.
Inspired by the objectness score in object detection~\cite{fasterrcnn,yolov3} and the presence head of SAM~3~\cite{sam3}, we introduce an MLP presence head that predicts a separate presence score, indicating whether the target lies in the search region, as illustrated in \cref{fig:arch}(b).
The head decouples the prediction of target presence from localization: both positive and negative samples supervise the presence score, whereas only positive samples supervise localization in the box head.
Target presence and localization are thus learned in a single phase, and the tracking accuracy is retained (\cref{sec:exp-ablation}).

A low presence score triggers relocation.
When relocation is triggered, a second foveated search region, the \emph{relocation view}, is cropped around the last confident bounding box and fed into the tracker together with the search region cropped around the previous bounding box.
A predicted bounding box is confident if its IoU-aware classification score~\cite{vfnet} (IoU score), given by the box head, reaches a threshold.
As \method retains the KV caching of LoRATv2, the relocation view attends to the same template KV cache as the search region.
Relocation therefore requires encoding only one additional search region, and only on the frames where it is triggered.

\method-B224 improves the success score (SUC) of LoRATv2-B224 from 72.0\% to 74.7\% on LaSOT~\cite{lasot} and from 39.1\% to 42.1\% on VastTrack~\cite{vasttrack}, and runs at 591\,fps with 25.2\,G MACs.
We denote \method-B224 with relocation as \method-B224+.
\method-B224+ reaches 76.1\% on LaSOT.
Relocation is triggered on 2.55\% of the frames of LaSOT, and the relocation view reuses the template KV cache already computed for tracking, so the average cost per frame increases from 25.2\,G to 25.8\,G MACs.
\method-L378 improves the SUC of LoRATv2-L378 from 76.1\% to 76.9\% on LaSOT and from 44.2\% to 48.7\% on VastTrack, and \method-L378+ reaches 78.1\% on LaSOT.
As shown in \cref{fig:profile}, \method-B224+ improves the SUC of LoRATv2-B224 on the LaSOT challenge attributes fast motion, full occlusion, and out-of-view by 6.81\%, 4.72\%, and 6.26\%.

Our contributions can be summarized as follows:
\begin{enumerate}
\item \textbf{Foveated Search Region:} We propose a foveated search region, which covers four times the area of a uniform search region with the same number of tokens and the same sampling density at the center.
As the foveated search region encodes the positional prior in the input, \method removes the Hanning window penalty.
\item \textbf{Presence Head and Low-Cost Relocation:} We introduce a presence head that decouples the prediction of target presence from localization, allowing \method to learn both tasks in a single phase while retaining tracking accuracy.
When a low presence score triggers relocation, the tracker encodes only one additional search region (the relocation view) and reuses the template KV cache, incurring a low additional inference cost.
\item We demonstrate the effectiveness of \method through extensive experiments.
Both variants of \method achieve state-of-the-art results on multiple benchmarks at high speed.
\end{enumerate}
\section{Related Work}
\label{sec:related}

\paragraph{One-Stream Transformer Trackers.} One-stream trackers process the template and the search region jointly in a single Transformer backbone, which unifies feature extraction and relation modeling, as in OSTrack~\cite{ostrack} and MixFormer~\cite{mixformer}.
Some Transformer trackers add temporal context.
STARK-ST~\cite{stark} and MixFormer update an online template at a fixed interval and use a score head, trained in a separate phase, to assess its reliability.
ODTrack~\cite{odtrack}, AQATrack~\cite{aqatrack} and EVPTrack~\cite{evptrack} propagate temporal tokens or queries across frames, and HIPTrack~\cite{hiptrack} builds prompts from stored features of past frames.
SPMTrack~\cite{spmtrack} feeds three reference frames and the search region into one encoder.
LoRAT~\cite{lorat} adapts a frozen pre-trained ViT backbone with LoRA~\cite{lora}, and LoRATv2~\cite{loratv2} introduces frame-wise causal attention with KV caching and stream-specific LoRA.
Building on LoRATv2, DTPTrack~\cite{dtptrack} encodes its template and reference frames on every frame and adds a temporal reliability calibrator and prior tokens.

\paragraph{Search Regions and Re-Detection.} Trackers commonly crop a local search region around the previously predicted target position~\cite{kcf,siamfc,ostrack}.
Since SiamFC~\cite{siamfc}, many Siamese and Transformer trackers have applied a Hanning window penalty to the score map, which penalizes large displacements and introduces a positional prior~\cite{ostrack}.
Some methods sample the input at a spatially varying density.
Learning to Zoom~\cite{ltz} samples salient regions more densely, and FOVEA~\cite{fovea} magnifies regions around the detections of the previous frame.
For ViTs, mixed-resolution tokenization~\cite{quadformer} and foveated tokenization~\cite{sst} divide an image into patches of different sizes and downsample each patch to one size before a shared patch embedding.
In tracking, ZoomTrack~\cite{zoomtrack} solves a quadratic program on every frame to zoom in on the previous bounding box and extends the crop side from 4 to 5 box sizes at an unchanged input size, and CPDTrack~\cite{cpdtrack} feeds a central crop and the whole frame as two streams on every frame.
For a lost target, DaSiamRPN~\cite{dasiam} trains with negative samples and enlarges its search region iteratively after a failure, long-term trackers combine a verifier with a global re-detector~\cite{splt,ltmu}, and GlobalTrack~\cite{globaltrack} and Siam R-CNN~\cite{siamrcnn} replace local search with a search over the whole frame.
SAM~2~\cite{sam2} predicts whether the object is present in a frame, SAM~3~\cite{sam3} decouples recognition and localization with a presence head, and FocusTrack~\cite{focustrack} enlarges a uniform search region on anti-UAV benchmarks when a presence logit and the classification peak are both low.

\section{Method}
\label{sec:method}

\method builds upon LoRATv2~\cite{loratv2} and introduces two designs to address target loss outside the search region.
We first revisit LoRATv2 (\cref{sec:revisit}) and extend it to five streams (\cref{sec:overview}).
We then describe the foveated search region (\cref{sec:foveal}), the presence head with relocation (\cref{sec:presence}), and the heads and the training objective (\cref{sec:heads}).

\subsection{Revisiting LoRATv2}
\label{sec:revisit}

\paragraph{One-Stream Architecture.} LoRATv2 follows the one-stream Transformer tracker paradigm.
The template and the search region are divided into patches, linearly projected to tokens and concatenated into a single token sequence, which is processed by a frozen ViT backbone with LoRA modules~\cite{lora}.
An MLP-based head network, the box head, predicts the bounding box of the target and an IoU-aware classification score~\cite{vfnet} (IoU score) for every search region token.
The IoU score estimates the IoU between the predicted bounding box and the ground-truth bounding box of the target.
During training, its label is this IoU for a foreground token (one that intersects the target) and zero for a background token~\cite{lorat}.
At inference, the tracker outputs the bounding box predicted at the token with the highest IoU score.

\paragraph{Frame-Wise Causal Attention and KV Caching.} LoRATv2 replaces full self-attention with frame-wise causal attention, in which the tokens of a stream attend only to the tokens of the same stream and of the preceding streams.
The template tokens are therefore independent of the search region.
Their keys and values are computed once, cached and reused in all subsequent frames (KV caching), which avoids re-encoding the template.

\paragraph{Stream-Specific LoRA.} Under frame-wise causal attention, the streams differ in the context they attend to.
LoRATv2 therefore assigns each stream its own set of LoRA modules on the frozen backbone.

\subsection{Extending LoRATv2 to Five Streams}
\label{sec:overview}

\paragraph{Token Sequence.} \method retains the one-stream architecture, frame-wise causal attention and KV caching of LoRATv2 and, as illustrated in \cref{fig:arch}, extends the token sequence to five streams: the initial template $z_0$, three online templates $z_1$, $z_2$ and $z_3$, which are selected during tracking (\cref{sec:setup}), and the search region $x$.
The four templates have the same size, which is smaller than that of the search region.

\paragraph{LoRA Modules.} Each of the five streams has its own set of LoRA modules, as in the stream-specific LoRA of LoRATv2.
At inference, the LoRA modules of each stream are merged into the backbone weights~\cite{lora}.

\paragraph{Single-Phase Training.} \method trains the five streams jointly in a single phase.
Following common practice~\cite{dsn,detr}, we attach an auxiliary head to each online-template stream during training to stabilize the optimization, which avoids the two-phase progressive training of LoRATv2.
Each auxiliary head is supervised with the loss functions of the box head, computed with the ground-truth bounding box of the target in its own stream (\cref{sec:heads}).

\subsection{Foveated Search Region}
\label{sec:foveal}

\begin{figure}[t]
\centering
\input{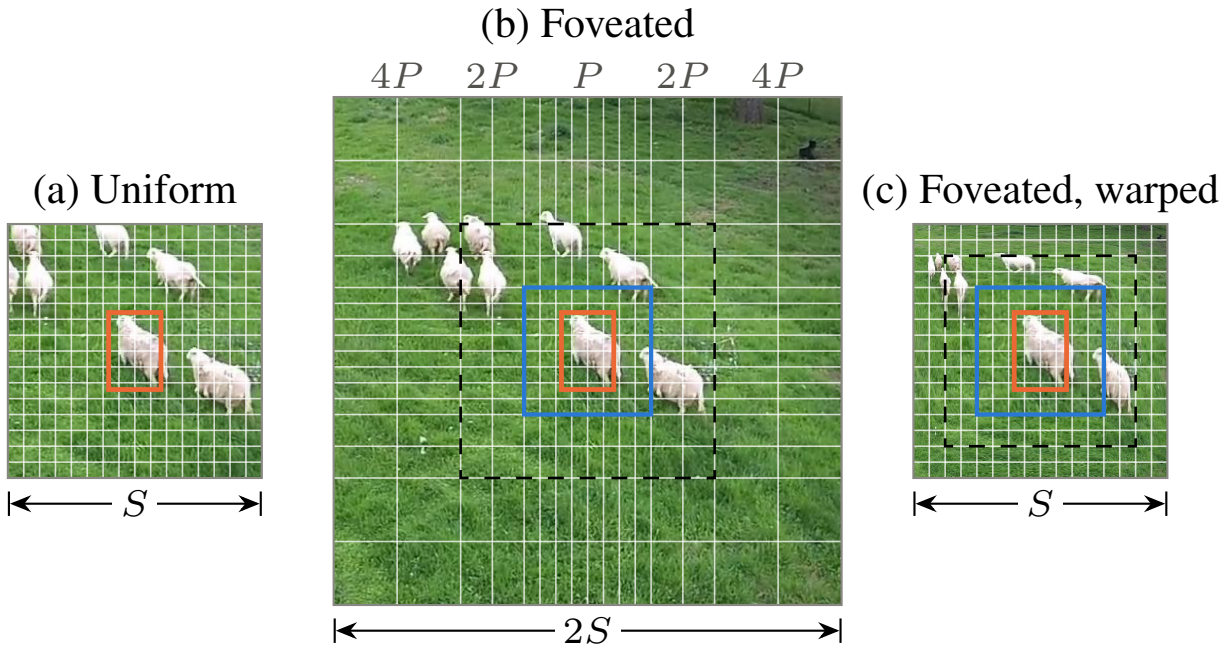}
\caption{Search regions, illustrated for $16 \times 16$ patches.
(a) Uniform.
(b) Foveated search region of the first implementation: the central $8 \times 8$ patches (blue) have the patch size $P$ of (a), and two outer tiers of $2P$ and $4P$ extend the side to $2S$.
(c) Foveated search region of the second implementation: the patch-level warp resamples every patch to $P \times P$ pixels.
Orange: previous bounding box.
Dashed: the region covered by (a).}
\label{fig:region}
\end{figure}

Visual trackers commonly crop a square region around the previous bounding box, with an area proportional to that of the box, and scale it to a fixed size~\cite{srdcf,siamfc,ostrack}.
The region is sampled at a uniform density.
In this paper, we refer to the resulting search region as the \emph{uniform search region}.
We consider trackers with a ViT backbone~\cite{vit}, in which the search region is represented by a fixed grid of tokens.
To keep a fast-moving target inside the search region, a tracker can crop a larger area around the bounding box.
With a fixed, small number of tokens, the target then covers fewer tokens, which makes small targets difficult to localize~\cite{detr,focustrack}.
Increasing the number of tokens preserves the sampling density, but the computational cost of self-attention grows quadratically with the number of tokens~\cite{ostrack,zoomtrack}.
To resolve this dilemma, we introduce a foveated search region, which preserves the sampling density at its center and samples its periphery progressively more sparsely.
This design encodes the positional prior in the input itself, as the sampling density decreases from the center to the periphery.
As a result, \method no longer needs the Hanning window penalty~\cite{siamfc} (\cref{sec:exp-ablation}).
We first describe the uniform search region and then present two implementations of the foveated search region.

\paragraph{Uniform Search Region.} For a previous bounding box of width $w$ and height $h$, the uniform search region is a square centered on the box with side length
\begin{equation}
S = a\sqrt{wh},
\label{eq:side}
\end{equation}
where $a$ is the area factor, so the region covers $a^2$ times the area of the box, as in SRDCF~\cite{srdcf} and SiamFC~\cite{siamfc}.
The region is obtained by a crop-and-resize operation: the frame is scaled by the scale factor $s = NP/S$, and the region of $NP \times NP$ pixels is cropped, which the ViT splits into $N \times N$ patches of size $P$~\cite{vit}.
As an example, with an area factor of 4, a search region of $224 \times 224$ pixels and a patch size of 14, the uniform search region has $16 \times 16$ patches, as shown in \cref{fig:region}(a).

\paragraph{Foveated Search Region via Position-Dependent Patch Embedding.} The first implementation of the foveated search region increases the area factor and the size of the search region in pixels by the same factor, which leaves the scale factor $s$ unchanged.
To keep the number of tokens, the patch size increases from the center to the periphery, and the patch embedding weights of the ViT are resized to each patch size~\cite{flexivit}.
In the example of \cref{fig:region}(b), both are doubled, so the search region has $448 \times 448$ pixels, and the sizes $d_1 P, \ldots, d_N P$ of the $N$ patches along each axis are
\begin{equation}
(4, 4, 2, 2, \underbrace{1, \ldots, 1}_{8}, 2, 2, 4, 4) \cdot P.
\label{eq:profile}
\end{equation}
Along each axis, the central eight patches have the patch size $P$ of the uniform search region, and the two outer tiers of patch sizes $2P$ and $4P$ extend the side from $S$ to $2S$.
Hence, the same number of tokens covers four times the area.

\paragraph{Foveated Search Region via Patch-Level Warp.} The second implementation, which \method adopts, keeps the patch embedding unchanged and resamples every patch to $P \times P$ pixels, so that the input of the ViT has $NP \times NP$ pixels again, $224 \times 224$ in the example, as shown in \cref{fig:region}(c).
The foveated search region $x$ is obtained directly from the frame $I$ by a single image warp~\cite{fovea,ltzu}, which we call the patch-level warp:
\begin{equation}
x(u, v) = I\big(T_x(u), T_y(v)\big),
\label{eq:imwarp}
\end{equation}
where $(u, v) \in [0, NP)^2$ is a pixel of $x$, $T_x$ and $T_y$ map its coordinates to the frame, and its value is obtained by bilinear interpolation of $I$.
For a pixel at the relative position $\delta \in [0, 1)$ in the $i$-th patch along the horizontal axis, $u = (i - 1 + \delta) P$, the coordinate in the frame is
\begin{equation}
T_x(u) = c_x + \frac{P}{s} \Big( \sum_{k=1}^{i-1} d_k + \delta\, d_i - \frac{1}{2} \sum_{k=1}^{N} d_k \Big),
\label{eq:plwarp}
\end{equation}
where $(c_x, c_y)$ is the center of the previous bounding box, and $T_y(v)$ is defined in the same way with $c_y$.

\begin{figure}[t]
\centering
\input{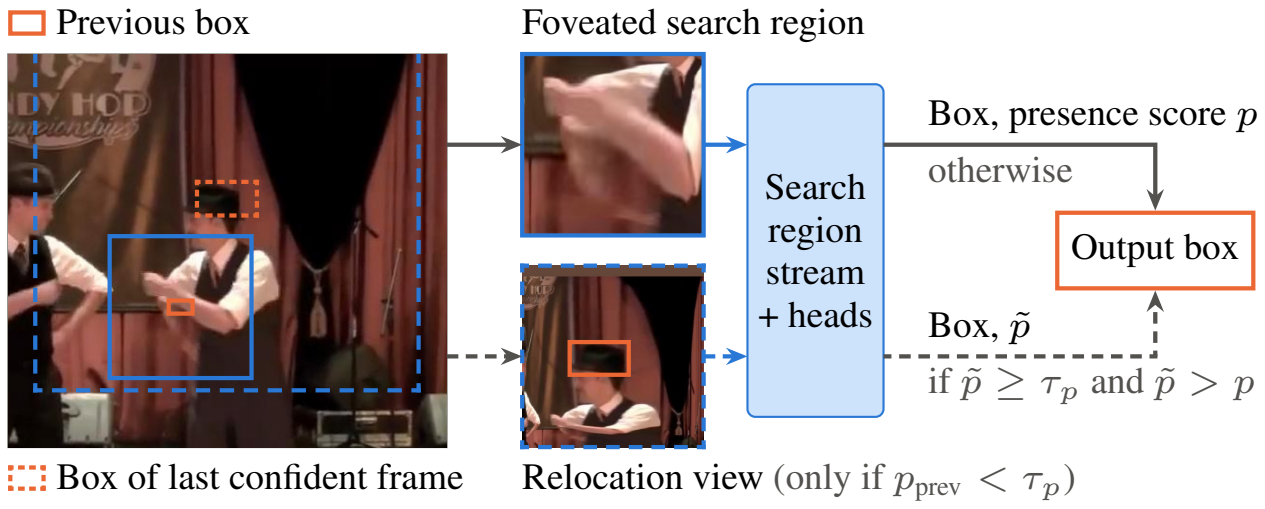}
\caption{Relocation.
If the presence score $p_\text{prev}$ of the output of the previous frame is below $\tau_p$, the relocation view, a second foveated search region centered on the bounding box of the last confident frame, is fed into the tracker in the same forward pass as the foveated search region.
If $\tilde{p} \ge \tau_p$ and $\tilde{p} > p$, the tracker outputs the prediction from the relocation view; otherwise, it outputs the prediction from the search region.
Dashed: only if $p_\text{prev} < \tau_p$.
In this example from LaSOT, the target, a hat, lies outside the search region and inside the relocation view; the orange box in the relocation view is the output.}
\label{fig:relocation}
\end{figure}

\subsection{Presence Head and Relocation}
\label{sec:presence}

The foveated search region enlarges the search region, but the target can still move out of it under fast motion or reappear outside it after full occlusion or out-of-view.
In such cases, the tracker must relocate the target.
A reliable signal for relocation must indicate whether the target is present or absent, and learning this distinction requires negative samples, in which the target is absent from the search region.
However, learning target presence jointly with localization can lower tracking accuracy~\cite{stark}.
We therefore introduce an MLP presence head, which decouples the prediction of target presence from localization: both positive and negative samples supervise the presence score, whereas only positive samples supervise localization in the box head (\cref{sec:heads}).
A low presence score triggers relocation.

\paragraph{MLP Presence Head.} Let $H \in \mathbb{R}^{N^2 \times D}$ denote the normalized output tokens of the search region stream, where $D$ is the token dimension.
As illustrated in \cref{fig:arch}, a learned query $q \in \mathbb{R}^{D}$ attends to $H$ through multi-head attention ($\mathrm{MHA}$) followed by layer normalization ($\mathrm{LN}$), and a three-layer MLP with the sigmoid function $\sigma$ predicts the presence score:
\begin{equation}
p = \sigma\Big(\mathrm{MLP}\big(\mathrm{LN}(\mathrm{MHA}(q, H, H))\big)\Big).
\label{eq:presence}
\end{equation}
The head is trained with the binary cross-entropy $\mathcal{L}_\text{presence}$ between $p$ and a label $y \in \{0, 1\}$, where $y = 1$ for a positive sample whose target center lies inside the search region and $y = 0$ for a negative sample (\cref{sec:setup}).
The remaining positive samples are excluded from $\mathcal{L}_\text{presence}$.
Analogous to the objectness score in object detection~\cite{fasterrcnn,yolov3}, the presence score indicates whether the target is present, and the IoU score estimates the quality of the bounding box.

\paragraph{Relocation.} On each frame, the tracker outputs a bounding box, its IoU score and a presence score.
A frame is \emph{confident} if the IoU score of its output reaches a threshold $\tau_c$, and the first frame is confident by definition.
If the presence score of the output of the previous frame is below a threshold $\tau_p$, one additional view of the current frame, the \emph{relocation view}, is fed into the tracker together with the search region, as shown in \cref{fig:relocation}.
The relocation view is a second foveated search region (\cref{sec:foveal}), centered on the bounding box of the last confident frame.
It has the same number of tokens as the search region.
Tracking is performed on the relocation view in the same way as on the search region, and the template KV cache is reused.
The tracker then compares the presence score $p$ predicted from the search region with the presence score $\tilde{p}$ predicted from the relocation view: if $\tilde{p} \ge \tau_p$ and $\tilde{p} > p$, it outputs the prediction from the relocation view; otherwise, it outputs the prediction from the search region.

\subsection{Heads and Objective}
\label{sec:heads}

As illustrated in \cref{fig:arch}, the box head on the search region stream follows LoRATv2 (\cref{sec:revisit}).
The MLP presence head (\cref{sec:presence}) operates on the same stream.
Each auxiliary head has the same architecture as the box head and predicts the target box in the crop of its online-template stream.
The training loss is defined by
\begin{equation}
\mathcal{L} = \sum_{m \in \{z_1, z_2, z_3, x\}} \left( \mathcal{L}^m_\text{cls} + \mathcal{L}^m_\text{box} \right) + \mathcal{L}_\text{presence},
\label{eq:loss}
\end{equation}
where $\mathcal{L}_\text{cls}$ is a binary cross-entropy with IoU-aware soft labels~\cite{lorat}, $\mathcal{L}_\text{box}$ is the GIoU loss~\cite{giou} and $\mathcal{L}_\text{presence}$ is the loss of the presence head (\cref{sec:presence}).
The losses of stream $m$ are computed with the ground-truth bounding box of the target in this stream.
The losses of the box head on the search region stream apply to positive samples only.
The online templates contain the target in both positive and negative samples, so the losses of the auxiliary heads apply to all samples.
\section{Experiments}
\label{sec:experiments}

\subsection{Implementation Details}
\label{sec:setup}

\paragraph{Model Variants.} We present two variants with the DINOv2~\cite{dinov2} backbone.
\method-B224 uses the ViT-B/14 configuration, templates of $112 \times 112$ pixels and a search region of $224 \times 224$ pixels ($16 \times 16$ tokens) with the patch sizes of \cref{eq:profile}.
\method-L378 uses the ViT-L/14 configuration, templates of $196 \times 196$ pixels and a search region of $378 \times 378$ pixels ($27 \times 27$ tokens).
Both variants use the area factor $a = 4$ (\cref{eq:side}), and their LoRA modules have rank $r = 64$ and apply to all linear layers of the Transformer blocks.
\method-B224 and \method-L378 denote the trackers without relocation, and a plus sign, as in \method-B224+ and \method-L378+, indicates the same weights with relocation (\cref{sec:presence}).

\paragraph{Training.} Both variants are trained with the same settings.
The patch embedding and the Transformer blocks of the ViT are frozen, and we train the LoRA modules, the heads, the output normalization layers and the positional embedding.
We use the training splits of LaSOT~\cite{lasot}, TrackingNet~\cite{trackingnet}, GOT-10k~\cite{got10k} (excluding 1k sequences as in~\cite{vot}) and COCO~\cite{coco}, and train for 170 epochs of 131,072 samples with a batch size of 128.
For each training sample, we sample five frames from one sequence, which serve as the initial template $z_0$, the online templates $z_1$, $z_2$ and $z_3$, and the search region.
The frames of a positive sample are sampled as in SPMTrack~\cite{spmtrack}.
To ensure enough training samples in the periphery of the foveated search region, namely the regions with patch sizes $2P$ and $4P$ shown in \cref{fig:region}(b), we place the target center of 25\% of the positive samples in these regions.
The search regions of the remaining positive samples are cropped around the ground-truth bounding box with a translation jitter~\cite{atom,siamrpnpp} of 1.
All search regions are cropped with a scale jitter of 0.25.
20\% of the training samples are negative samples.
In a negative sample, the templates are sampled in the same way as in a positive sample, and the search region is cropped next to the target, around another object, or from a frame in which the target is absent.
For the one-shot protocol of GOT-10k, a separate model of each variant is trained on the full GOT-10k training split for 100 epochs.
All other settings follow LoRATv2~\cite{loratv2}.
The models are trained on 2 $\times$ NVIDIA A100 GPUs.

\paragraph{Inference.} We set the presence score threshold $\tau_p = 0.5$ and the IoU score threshold $\tau_c = 0.85$ (\cref{sec:presence}).
The online templates are selected from a buffer of at most 16 confident frames with the selection rule of SPMTrack~\cite{spmtrack}.
More details are provided in the supplementary material.
Both variants track with merged LoRA modules.

\subsection{State-of-the-Art Comparison}
\label{sec:sota}

\begin{table*}[t]
\centering
\caption{Comparison with state-of-the-art trackers on LaSOT, VastTrack, \lasotext, TrackingNet, GOT-10k and TNL2K (SUC, P$_\text{norm}$ and P in \%; GOT-10k: AO in the one-shot protocol).
A plus sign indicates tracking with relocation; the MACs and the FPS of these rows are averages over the frames of LaSOT.
Bold indicates the best result in each group and underline the second-best.}
\label{tab:sota}
\footnotesize
\setlength{\tabcolsep}{5pt}
\begin{tabular}{llcccccccc}
\toprule
Tracker & Input & LaSOT & VastTrack & \lasotext & TrackingNet & GOT-10k & TNL2K & MACs (G) & FPS \\
 & & SUC / P$_\text{norm}$ / P & SUC / P$_\text{norm}$ / P & SUC / P$_\text{norm}$ / P & SUC & AO & SUC & & \\
\midrule
OSTrack-256~\cite{ostrack} & 256 & 69.1 / 78.7 / 75.2 & -- & 47.4 / 57.3 / 53.3 & 83.1 & 71.0 & 54.3 & 22.6 & 379 \\
OSTrack-Zoom~\cite{zoomtrack} & 256 & 70.2 / -- / 76.2 & -- & 50.5 / -- / 57.4 & 83.2 & 73.5 & 56.5 & 22.6 & 375 \\
SeqTrack-B256~\cite{seqtrack} & 256 & 69.9 / 79.7 / 76.3 & -- & 49.5 / 60.8 / 56.3 & 83.3 & 74.7 & 54.9 & 76.9 & 143 \\
EVPTrack-224~\cite{evptrack} & 224 & 70.4 / 80.9 / 77.2 & -- & 48.7 / 59.5 / 55.1 & 83.5 & 73.3 & 57.5 & 23.2 & 228 \\
ARTrackV2-256~\cite{artrackv2} & 256 & 71.6 / 80.2 / 77.2 & -- & 50.8 / 61.9 / 57.7 & \underline{84.9} & \underline{75.9} & 59.2 & 50.2 & 146 \\
AQATrack-256~\cite{aqatrack} & 256 & 71.4 / 81.9 / 78.6 & -- & 51.2 / 62.2 / 58.9 & 83.8 & 73.8 & 57.8 & 28.3 & 195 \\
LoRAT-B-224~\cite{lorat} & 224 & 71.7 / 80.9 / 77.3 & 38.7 / -- / 37.8 & 50.3 / 61.6 / 57.1 & 83.5 & 72.1 & 58.8 & 29.8 & 767 \\
LoRATv2-B224~\cite{loratv2} & 224 & 72.0 / 81.3 / 77.9 & 39.1 / -- / 38.7 & -- & 84.1 & 74.7 & 59.6 & 24.9 & 649 \\
DTPTrack-B224~\cite{dtptrack} & 224 & 74.3 / 83.6 / 80.7 & 40.7 / -- / 40.2 & -- & \textbf{85.6} & \textbf{76.5} & \underline{60.3} & 53.4 & 65 \\
\midrule
\rowcolor{gray!15} \method-B224 & 224 & \underline{74.7} / \underline{84.4} / \underline{81.5} & \underline{42.1} / \underline{46.0} / \underline{43.0} & \underline{54.3} / \underline{66.0} / \underline{61.7} & 84.5 & 75.4 & 59.9 & 25.2 & 591 \\
\rowcolor{gray!15} \method-B224+ & 224 & \textbf{76.1} / \textbf{86.1} / \textbf{83.1} & \textbf{42.6} / \textbf{46.4} / \textbf{43.5} & \textbf{55.9} / \textbf{68.0} / \textbf{63.8} & 84.2 & 75.1 & \textbf{60.4} & 25.8 & 576 \\
\midrule
ARTrackV2-L384~\cite{artrackv2} & 384 & 73.6 / 82.8 / 81.1 & -- & 53.4 / 63.7 / 60.2 & 86.1 & 79.5 & 61.6 & 392.5 & 51 \\
LoRAT-L-378~\cite{lorat} & 378 & 75.1 / 84.1 / 82.0 & 43.9 / -- / 45.8 & \underline{56.6} / \textbf{69.0} / \textbf{65.1} & 85.6 & 77.5 & 62.3 & 325.0 & 214 \\
LoRATv2-L378~\cite{loratv2} & 378 & 76.1 / 85.1 / 83.1 & 44.2 / -- / 46.7 & -- & 85.7 & 78.2 & 62.4 & 268.3 & 188 \\
SPMTrack-L~\cite{spmtrack} & 378 & 76.8 / 85.9 / 84.0 & -- & -- & 86.9 & \underline{80.0} & 63.7 & 581.7 & 42 \\
DTPTrack-L378~\cite{dtptrack} & 378 & \underline{77.5} / \underline{86.5} / \underline{84.7} & 47.2 / -- / 49.7 & -- & 86.9 & \textbf{80.3} & 63.7 & 578.5 & 33 \\
\midrule
\rowcolor{gray!15} \method-L378 & 378 & 76.9 / 85.8 / 84.2 & \underline{48.7} / \underline{53.5} / \underline{52.6} & 56.0 / \underline{67.9} / \underline{64.0} & \textbf{87.2} & 79.6 & \underline{64.1} & 279.4 & 215 \\
\rowcolor{gray!15} \method-L378+ & 378 & \textbf{78.1} / \textbf{87.3} / \textbf{85.6} & \textbf{49.2} / \textbf{54.1} / \textbf{53.1} & \textbf{56.8} / \textbf{69.0} / \textbf{65.1} & \underline{87.0} & 79.3 & \textbf{64.7} & 287.0 & 209 \\
\bottomrule
\end{tabular}
\vspace{-1em}
\end{table*}

We compare \method with published results of trackers that are trained on the same four datasets, in two groups: \method-B224 with trackers that use a base-size backbone and an input of at most 256 pixels, and \method-L378 with trackers that use a ViT-L backbone and an input of 378 or 384 pixels.
\Cref{tab:sota} reports the results on LaSOT, VastTrack, \lasotext, TrackingNet, GOT-10k and TNL2K.
Trackers that are also trained on VastTrack are outside this comparison, and some of them achieve higher scores on individual benchmarks.

On LaSOT~\cite{lasot}, VastTrack~\cite{vasttrack}, \lasotext~\cite{lasotext} and TNL2K~\cite{tnl2k}, \method-B224+ and \method-L378+ achieve the highest SUC in their groups.
\method-B224 improves the SUC of LoRATv2-B224 from 72.0\% to 74.7\% on LaSOT and from 39.1\% to 42.1\% on VastTrack, and \method-L378 improves that of LoRATv2-L378 from 76.1\% to 76.9\% and from 44.2\% to 48.7\%.
On TrackingNet~\cite{trackingnet} and GOT-10k~\cite{got10k}, which is evaluated under its one-shot protocol, \method-B224 achieves 84.5\% and 75.4\%, compared with 85.6\% and 76.5\% for DTPTrack-B224, and \method-L378 achieves 87.2\% and 79.6\%, compared with 86.9\% and 80.3\% for DTPTrack-L378.
The \lasotext scores of \method are the means of three evaluation runs.

\paragraph{Efficiency Comparison.} The MACs and the speed of all trackers in \cref{tab:sota} are measured on one NVIDIA GeForce RTX 5090 GPU.
\method-B224 runs at 591\,fps with 25.2\,G MACs, compared with 24.9\,G MACs for LoRATv2-B224 and 53.4\,G MACs for DTPTrack-B224.
\method-L378 runs at 215\,fps with 279.4\,G MACs, compared with 268.3\,G MACs for LoRATv2-L378 and 578.5\,G MACs for DTPTrack-L378.
When relocation is triggered, the tracker encodes one additional search region, the relocation view.
Relocation is triggered on 2.55\% of the frames of LaSOT and 14.38\% of the frames of VastTrack for \method-B224+, and on 2.71\% and 14.05\% for \method-L378+.
Averaged over the frames of LaSOT, relocation thus increases the cost per frame from 25.2\,G to 25.8\,G MACs for \method-B224+ and from 279.4\,G to 287.0\,G MACs for \method-L378+.

\subsection{Ablation Studies}
\label{sec:exp-ablation}

\begin{table*}[t]
\centering
\caption{From LoRATv2-B224 to \method-B224+.
SUC and P (\%) on LaSOT and VastTrack, without and with the window penalty; in parentheses, the difference in SUC from the row above.
Row 1 evaluates the released weights of LoRATv2-B224 in our evaluation code with a window weight of 0.4.}
\label{tab:ladder}
\footnotesize
\setlength{\tabcolsep}{2.5pt}
\begin{tabular}{@{}lcccccccc@{}}
\toprule
 & \multicolumn{4}{c}{Without window penalty} & \multicolumn{4}{c}{With window penalty} \\
\cmidrule(lr){2-5}\cmidrule(lr){6-9}
 & \multicolumn{2}{c}{LaSOT} & \multicolumn{2}{c}{VastTrack} & \multicolumn{2}{c}{LaSOT} & \multicolumn{2}{c}{VastTrack} \\
\cmidrule(lr){2-3}\cmidrule(lr){4-5}\cmidrule(lr){6-7}\cmidrule(lr){8-9}
 & SUC & P & SUC & P & SUC & P & SUC & P \\
\midrule
1\;\;LoRATv2-B224 (released weights) & 57.46 & 62.11 & 33.95 & 33.80 & 71.76 & 77.65 & 39.28 & 39.00 \\
2\;\;Five-stream baseline & 62.23\,{\scriptsize $(+4.77)$} & 66.95 & 33.28\,{\scriptsize $(-0.67)$} & 33.03 & 73.15\,{\scriptsize $(+1.39)$} & 78.93 & 38.56\,{\scriptsize $(-0.72)$} & 38.22 \\
3\;\;+ Auxiliary heads & 63.08\,{\scriptsize $(+0.85)$} & 68.08 & 34.26\,{\scriptsize $(+0.98)$} & 34.25 & 73.79\,{\scriptsize $(+0.64)$} & 80.17 & 39.33\,{\scriptsize $(+0.77)$} & 39.12 \\
4\;\;+ Foveated search region & 73.50\,{\scriptsize $(+10.42)$} & 79.54 & 42.00\,{\scriptsize $(+7.74)$} & 42.95 & 74.35\,{\scriptsize $(+0.56)$} & 80.47 & 41.30\,{\scriptsize $(+1.97)$} & 41.31 \\
5\;\;+ Presence head, negatives (\method-B224) & 74.74\,{\scriptsize $(+1.24)$} & 81.49 & 42.14\,{\scriptsize $(+0.14)$} & 42.98 & 75.85\,{\scriptsize $(+1.50)$} & 82.70 & 40.99\,{\scriptsize $(-0.31)$} & 40.88 \\
6\;\;+ Relocation (\method-B224+) & 76.12\,{\scriptsize $(+1.38)$} & 83.08 & 42.56\,{\scriptsize $(+0.42)$} & 43.51 & 76.32\,{\scriptsize $(+0.47)$} & 83.14 & 41.43\,{\scriptsize $(+0.44)$} & 41.46 \\
\bottomrule
\end{tabular}
\vspace{-8pt}
\end{table*}

We conduct ablation studies on the B-224 variant.
Following LoRATv2, all results are reported in SUC and precision (P) on LaSOT and VastTrack.
Unless otherwise noted, the scores are reported without the window penalty.
The component comparisons in \cref{tab:region} are conducted on \method-B224, with relocation disabled.

\paragraph{From LoRATv2 to \method.} \Cref{tab:ladder} builds \method-B224+ from LoRATv2-B224 in five steps and reports every row without and with the window penalty.
Row 1 is LoRATv2-B224 in its released configuration, with one template of $224 \times 224$ pixels and a DINOv2 checkpoint with registers~\cite{registers}.
Row 2 is the five-stream baseline: the five streams of \cref{sec:overview} with stream-specific LoRA and a uniform search region.
The step from row 1 to row 2 thus changes the number and size of the templates, the backbone checkpoint and the tracking pipeline at once, and row 2 serves as the starting point of the component steps.
Row 3 adds the auxiliary heads, row 4 replaces the uniform search region with the foveated search region and its training settings (\cref{sec:setup}), row 5, \method-B224, adds the presence head and its negative samples, and row 6, \method-B224+, adds relocation on the weights of row 5.
Without the window penalty, \method-B224+ (row 6) outperforms LoRATv2-B224 (row 1) by 18.66\% on LaSOT and 8.61\% on VastTrack.
With the window penalty on both rows, the differences are 4.56\% and 2.15\%.
Adding the training-only auxiliary heads (row 2 to row 3) improves the SUC by 0.85\% on LaSOT and 0.98\% on VastTrack, and by 0.64\% and 0.77\% with the window penalty on both rows.

\paragraph{Foveated Search Region.} As shown in \cref{tab:ladder}, replacing the uniform search region with the foveated search region (row 3 to row 4) improves the SUC from 63.08\% to 73.50\% on LaSOT and from 34.26\% to 42.00\% on VastTrack.
With the window penalty on both rows, the improvements are 0.56\% and 1.97\%.

\paragraph{Search Region Design.} \Cref{tab:region} compares search region designs in \method-B224, each with 256 search region tokens.
A uniform search region with area factor $a = 8$ (covering the same region as the foveated search region) is 2.67\% lower in SUC on LaSOT and 3.39\% lower on VastTrack, which shows the benefit of the dense center.
A smooth warp, a cubic coordinate mapping covering the same region, is 0.78\% lower on LaSOT and 0.35\% lower on VastTrack than the foveated search region.
The ZoomTrack-style module replaces the fixed patch sizes with the non-uniform resizing of ZoomTrack~\cite{zoomtrack}, solved on every frame for a square crop with a side of $5\sqrt{wh}$, and is trained with the crop jitter of the released ZoomTrack configuration.
Its SUC is 1.12\% lower than that of the foveated search region on LaSOT and 1.94\% lower on VastTrack.

\paragraph{Presence Head and Relocation.} As shown in \cref{tab:ladder}, adding the presence head, its negative samples and relocation (row 4 to row 6) improves the SUC by 2.62\% on LaSOT; on VastTrack, the SUC is 42.00\% in row 4 and 42.56\% in row 6.
Compared with row 4, \method-B224 (row 5) changes the SUC by $+1.24\%$ on LaSOT and $+0.14\%$ on VastTrack, so learning the presence head with negative samples in the same phase retains the tracking accuracy.
Relocation (row 6) adds a further 1.38\% on LaSOT; on VastTrack, the SUC is 42.14\% for \method-B224 and 42.56\% for \method-B224+.
\begin{table}[t]
\centering
\caption{Search regions in \method-B224, without the window penalty (SUC and P, \%).}
\label{tab:region}
\footnotesize
\setlength{\tabcolsep}{2.4pt}
\begin{tabular}{@{}p{3.9cm}cccc@{}}
\toprule
 & \multicolumn{2}{c}{LaSOT} & \multicolumn{2}{c}{VastTrack} \\
\cmidrule(lr){2-3}\cmidrule(lr){4-5}
Search region & SUC & P & SUC & P \\
\midrule
\raggedright Uniform ($a = 4$) & 62.15 & 67.55 & 33.99 & 33.97 \\
\raggedright Uniform ($a = 8$) & 72.07 & 77.16 & 38.75 & 38.05 \\
\raggedright ZoomTrack-style module~\cite{zoomtrack} & 73.62 & 79.67 & 40.20 & 40.45 \\
\raggedright Smooth warp & 73.96 & 80.28 & 41.79 & 42.42 \\
\raggedright Foveated (\method-B224) & \textbf{74.74} & \textbf{81.49} & \textbf{42.14} & \textbf{42.98} \\
\bottomrule
\end{tabular}
\vspace{-8pt}
\end{table}

\paragraph{Relocation Strategies.} \Cref{tab:reloc} compares the relocation of \method-B224+ (row 5) with strategies of prior work on the same weights: the local-to-global expansion of DaSiamRPN~\cite{dasiam} (row 2), a whole-frame view when relocation is triggered~\cite{ltmu,mbmd} (row 3; on every frame in~\cite{globaltrack,siamrcnn}) and a $3 \times 3$ grid of sliding windows around the box of the last confident frame~\cite{splt} (row 4).
Rows 2 to 4 trigger relocation and select the output with the same conditions on the presence scores as \method-B224+ (\cref{sec:presence}), with $\tilde{p}$ taken from the view with the highest presence score.
Compared with row 1, rows 2 to 5 add 0.23\%, 0.34\%, 0.50\% and 1.38\% in SUC on LaSOT.
On VastTrack, rows 2 and 3 are 0.92\% and 1.49\% below row 1, row 4 is within 0.06\% of it, and row 5 achieves 42.56\%.

\paragraph{Window Penalty.} We mix the Hanning window into the IoU score map with a weight of 0.4.
As shown in \cref{tab:ladder}, for LoRATv2-B224 (row 1), the window penalty improves the SUC by 14.30\% on LaSOT and 5.33\% on VastTrack.
For \method-B224+ (row 6), the SUC changes by $+0.20\%$ on LaSOT and $-1.13\%$ on VastTrack.
With the foveated search region, the window penalty thus ceases to improve the SUC consistently, which is consistent with the positional prior encoded in the input (\cref{sec:foveal}).

\begin{table}[t]
\centering
\caption{Relocation strategies on the weights of \method-B224, without the window penalty (SUC and P, \%).
Row 1 is \method-B224, rows 2 to 4 implement strategies of prior work, and row 5 is \method-B224+.
Views: additional views per 100 tracked frames on LaSOT.}
\label{tab:reloc}
\footnotesize
\setlength{\tabcolsep}{2.4pt}
\begin{tabular}{@{}lccccc@{}}
\toprule
 & \multicolumn{2}{c}{LaSOT} & \multicolumn{2}{c}{VastTrack} & \\
\cmidrule(lr){2-3}\cmidrule(lr){4-5}
Relocation & SUC & P & SUC & P & Views \\
\midrule
1\;\;Without relocation & 74.74 & 81.49 & 42.14 & 42.98 & 0 \\
2\;\;Expanding search region~\cite{dasiam} & 74.97 & 81.60 & 41.22 & 41.10 & 1.97 \\
3\;\;Whole-frame view~\cite{ltmu,mbmd} & 75.08 & 81.60 & 40.65 & 40.15 & 2.18 \\
4\;\;Sliding windows~\cite{splt} & 75.24 & 81.90 & 42.20 & 43.17 & 15.98 \\
\midrule
5\;\;\method-B224+ & \textbf{76.12} & \textbf{83.08} & \textbf{42.56} & \textbf{43.51} & 2.55 \\
\bottomrule
\end{tabular}
\vspace{-10pt}
\end{table}

\section{Conclusion}
\label{sec:conclusion}

In this paper, we present \method, a one-stream tracker with a foveated search region and a presence head.
The foveated search region covers a larger area with the same number of tokens and preserves the sampling density at its center, which improves the tracking accuracy and allows \method to remove the Hanning window penalty.
The presence head decouples the prediction of target presence from localization, making its presence score a reliable signal of when relocation is needed, and relocation incurs a low additional inference cost.
Both variants of \method achieve state-of-the-art results on multiple benchmarks at high speed.
{
    \small
    \bibliographystyle{ieeenat_fullname}
    \bibliography{main}
}

\clearpage
\setcounter{page}{1}
\maketitlesupplementary
\appendix

This supplementary material provides the inference details (\cref{sec:suppl-inference}), the results on additional benchmarks (\cref{sec:suppl-extra}) and more ablation studies (\cref{sec:suppl-ablation}).
Numbered sections, \cref*{tab:sota,tab:ladder,tab:region,tab:reloc}, \cref*{fig:profile,fig:arch,fig:region,fig:relocation} and \cref*{eq:side,eq:profile,eq:imwarp,eq:plwarp,eq:presence,eq:loss} refer to the main paper.

\section{Inference Details}
\label{sec:suppl-inference}

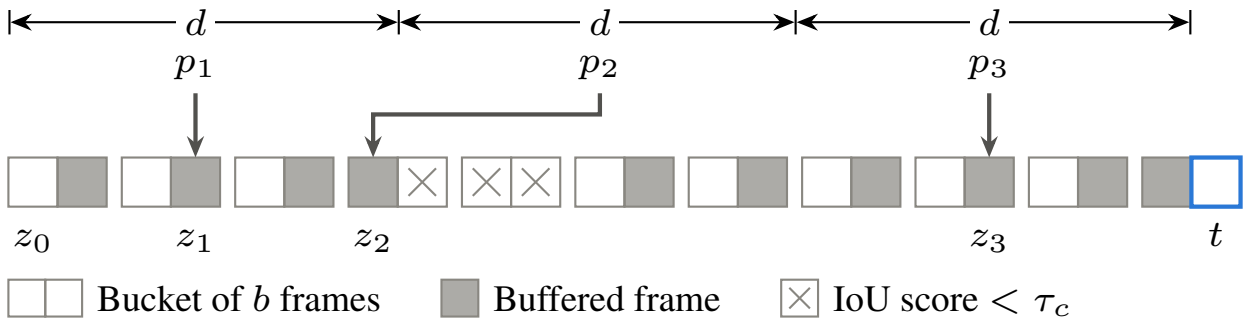
\begin{figure}[t]
\centering
\begin{tikzpicture}[x=1cm,y=1cm,font=\scriptsize,
    >={Stealth[length=4pt,width=3.2pt]},
    arrow/.style={->,thick,color=inkb},
    lab/.style={anchor=base,inner sep=0pt,outer sep=0pt,text depth=0pt},
    dimlab/.style={fill=white,inner sep=1.5pt},
    cell/.style={axisc,line width=0.4pt},
]
\definecolor{fovc}{HTML}{2A78D6}
\definecolor{axisc}{HTML}{898781}
\definecolor{inkb}{HTML}{52514E}
\colorlet{bufc}{axisc!70!white}
\def\tplC{0.325}%
\def\tplG{0.1}%
\def\tplB{2}%
\def\tplX#1{\pgfmathsetmacro\cx{#1*\tplC+floor(#1/\tplB)*\tplG}}
\def\tplBX#1{\tplX{#1}\pgfmathsetmacro\bx{\cx-(mod(#1,\tplB)==0)*(#1>0)*0.5*\tplG}}
\def\tplCross#1#2#3{%
  \draw[cell] (#1+0.22*#3,#2+0.22*#3) -- (#1+0.78*#3,#2+0.78*#3);%
  \draw[cell] (#1+0.22*#3,#2+0.78*#3) -- (#1+0.78*#3,#2+0.22*#3);%
}
\def\stI{I}\def\stB{B}\def\str{r}\def\stZ{Z}\def\stn{n}\def\stT{T}
\def\tplStatus{I,B,r,Z,r,B,Z,n,n,n,r,B,r,B,r,B,r,Z,r,B,B,T}
\foreach \s [count=\i from 0] in \tplStatus {
  \tplX{\i}
  \ifx\s\stB \fill[bufc] (\cx,0) rectangle ++(\tplC,\tplC); \fi
  \ifx\s\stZ \fill[bufc] (\cx,0) rectangle ++(\tplC,\tplC); \fi
  \ifx\s\stn \tplCross{\cx}{0}{\tplC} \fi
}
\foreach \s [count=\i from 0] in \tplStatus {
  \tplX{\i}
  \ifx\s\stT \else \draw[cell] (\cx,0) rectangle ++(\tplC,\tplC); \fi
}
\tplX{21}
\draw[fovc,line width=0.8pt] (\cx,0) rectangle ++(\tplC,\tplC);
\def\YZ{-0.262}
\foreach \f/\k in {0/0,3/1,6/2,17/3} {
  \tplX{\f}
  \node[lab] at (\cx+0.5*\tplC,\YZ) {$z_\k$};
}
\tplX{21}
\node[lab] at (\cx+0.5*\tplC,\YZ) {$t$};
\def\YE{0.61}%
\def\YA{0.75}%
\def\YP{0.89}%
\foreach \p/\z/\k in {3/3/1,10/6/2,17/17/3} {
  \tplX{\p}\pgfmathsetmacro\xp{\cx+0.5*\tplC}
  \tplX{\z}\pgfmathsetmacro\xz{\cx+0.5*\tplC}
  \node[lab] at (\xp,\YP) {$p_\k$};
  \ifnum\p=\z
    \draw[arrow] (\xp,\YA) -- (\xp,\tplC);
  \else
    \draw[arrow] (\xp,\YA) |- (\xz,\YE) -- (\xz,\tplC);
  \fi
}
\def\YD{1.22}
\foreach \a/\e/\p/\tips in {0/7/3/{|<->},7/14/10/{|<->},14/21/17/{|<->|}} {
  \tplBX{\a}\pgfmathsetmacro\xa{\bx}
  \tplBX{\e}\pgfmathsetmacro\xe{\bx}
  \tplX{\p}\pgfmathsetmacro\xp{\cx+0.5*\tplC}
  \draw[\tips,line width=0.4pt] (\xa,\YD) -- (\xe,\YD);
  \node[dimlab] at (\xp,\YD) {$d$};
}
\def\YL{-0.69}%
\pgfmathsetmacro\LS{0.75*\tplC}
\pgfmathsetmacro\ya{\YL+0.085-0.5*\LS}
\draw[cell] (0,\ya) rectangle ++(\LS,\LS);
\draw[cell] (\LS,\ya) rectangle ++(\LS,\LS);
\node[lab,anchor=base west] (l1) at (2*\LS+0.1,\YL) {Bucket of $b$ frames};
\path (l1.east); \pgfgetlastxy{\lx}{\ly}\pgfmathsetmacro\lx{\lx/28.45274+0.4}
\fill[bufc] (\lx,\ya) rectangle ++(\LS,\LS);
\draw[cell] (\lx,\ya) rectangle ++(\LS,\LS);
\node[lab,anchor=base west] (l2) at (\lx+\LS+0.1,\YL) {Buffered frame};
\path (l2.east); \pgfgetlastxy{\lx}{\ly}\pgfmathsetmacro\lx{\lx/28.45274+0.4}
\tplCross{\lx}{\ya}{\LS}
\draw[cell] (\lx,\ya) rectangle ++(\LS,\LS);
\node[lab,anchor=base west] (l3) at (\lx+\LS+0.1,\YL) {IoU score $<\tau_c$};
\end{tikzpicture}%
\caption{Selection of the online templates for tracking frame $t = 21$ (blue), with a buffer capacity of 16 frames.
Frames 7 to 9 have IoU scores below $\tau_c$ and are excluded from the buffer.
The other 17 tracked frames exceed the capacity, so $n = 1$ and $b = 2$, and the buffer retains the latest confident frame of each bucket.
The buffer thus contains 10 frames (gray).
The preceding frames are divided into three parts of $d = 7$ frames, and each online template $z_k$ is cropped from the latest buffered frame at or before the midpoint $p_k$ of the $k$-th part.
The initial template $z_0$ is cropped from frame~0.}
\label{fig:templates}
\end{figure}

\paragraph{Online Templates.} The selection of the online templates is based on the selection rule of SPMTrack~\cite{spmtrack}, but is constrained to a buffer of fixed size.
At frame $t$, SPMTrack selects the tracked frames at indexes $\lfloor t/3 \rfloor$ and $\lfloor 2t/3 \rfloor$ as its two online templates, which requires storing every tracked frame from index $\lfloor t/3 \rfloor$ onward.
\method uses three online templates and a buffer of 16 frames.
At frame $t$, for each online template $z_k$ ($k = 1, 2, 3$), \method selects the frame index
\begin{equation}
p_k = (k - 1) \lfloor t/3 \rfloor + \lfloor t/6 \rfloor,
\label{eq:templates}
\end{equation}
\ie, the midpoint of the $k$-th of three equal parts of the preceding frames.
Since only buffered frames are available, $z_k$ is cropped from the latest buffered frame at or before $p_k$.
If the buffer is empty or starts after $p_k$, the initial template $z_0$ is used.
Only confident tracked frames, \ie, tracked frames whose IoU score reaches the threshold $\tau_c$ (\cref*{sec:presence}), enter the buffer.
The buffer follows the strategy of online checkpointing~\cite{checkpointing}, which maintains a fixed number of stored states approximately uniformly spaced over a process of unknown length.
The frames are grouped into buckets of $b = 2^n$ consecutive frames, starting at frame 0, and the buffer retains the latest confident frame of each bucket.
Initially, $n = 0$, so every confident frame is stored.
Whenever a confident frame would cause the buffer to exceed 16 frames, $n$ is incremented by one and adjacent buckets are merged in pairs, each merged bucket retaining its latest frame.
For example, when every tracked frame is confident, the buffer retains frames $1, 2, \dots, 16$ after frame 16 ($n = 0$), frames $1, 3, \dots, 17$ after frame 17 ($n = 1$), and frames $3, 7, \dots, 31, 32$ after frame 32 ($n = 2$).
In this case, after $i$ frames are tracked,
\begin{equation}
n =
\begin{cases}
0, & i \le 16, \\
\lfloor \log_2 i \rfloor - 3, & i > 16.
\end{cases}
\label{eq:bucket}
\end{equation}
As a result, storage is limited to 16 frames, and a buffered frame is available near each index $p_k$ for any sequence length.
As $b$ grows with the sequence length, the online templates also change less often, which reduces the cost of the template updates (\cref{tab:suppl-buffer}).
\Cref{fig:templates} illustrates the selection.

\paragraph{Relocation View.} For the relocation view (\cref*{sec:presence}), $w$ and $h$ in \cref*{eq:side} are set to the median width and height of the bounding boxes of the last ten confident frames.

\section{Results on Additional Benchmarks}
\label{sec:suppl-extra}

\begin{table}[t]
\centering
\caption{Results of \method on NFS, OTB100 and UAV123 (SUC in \%).}
\label{tab:sota-extra}
\footnotesize
\setlength{\tabcolsep}{7pt}
\begin{tabular}{@{}lccc@{}}
\toprule
Tracker & NFS & OTB100 & UAV123 \\
\midrule
\method-B224 & 66.6 & 71.3 & 71.0 \\
\method-B224+ & 66.9 & 71.3 & 71.8 \\
\midrule
\method-L378 & 69.5 & 73.1 & 72.2 \\
\method-L378+ & 69.9 & 73.2 & 72.4 \\
\bottomrule
\end{tabular}
\end{table}

\Cref{tab:sota-extra} reports the SUC of \method on NFS, OTB100 and UAV123.
\textbf{NFS}~\cite{nfs} (30\,fps version), \textbf{OTB100}~\cite{otb100} and \textbf{UAV123}~\cite{uav123} comprise 100, 100 and 123 sequences.
\method-B224 achieves 66.6\%, 71.3\% and 71.0\%, and \method-B224+ achieves 66.9\%, 71.3\% and 71.8\%.
\method-L378 achieves 69.5\%, 73.1\% and 72.2\%, and \method-L378+ achieves 69.9\%, 73.2\% and 72.4\%.

\begin{table}[t]
\centering
\caption{Results of \method on VOT2020 and VOT-STb2022 (EAO, A and R).}
\label{tab:suppl-vot}
\footnotesize
\setlength{\tabcolsep}{3.2pt}
\begin{tabular}{@{}lcccccc@{}}
\toprule
 & \multicolumn{3}{c}{VOT2020} & \multicolumn{3}{c}{VOT-STb2022} \\
\cmidrule(lr){2-4}\cmidrule(lr){5-7}
Tracker & EAO & A & R & EAO & A & R \\
\midrule
\method-B224 & 0.328 & 0.474 & 0.829 & 0.565 & 0.797 & 0.839 \\
\method-B224+ & 0.328 & 0.474 & 0.832 & 0.571 & 0.797 & 0.846 \\
\midrule
\method-L378 & 0.337 & 0.478 & 0.848 & 0.600 & 0.814 & 0.867 \\
\method-L378+ & 0.338 & 0.478 & 0.852 & 0.607 & 0.814 & 0.874 \\
\bottomrule
\end{tabular}
\end{table}

\Cref{tab:suppl-vot} reports the results of \method on VOT2020~\cite{vot2020} and VOT-STb2022~\cite{vot2022}, the short-term bounding-box sub-challenge of VOT2022.
We evaluate \method in the baseline experiment of the official VOT toolkit and report expected average overlap (EAO), accuracy (A) and robustness (R).
\method outputs only bounding boxes, which are evaluated against ground-truth segmentation masks on VOT2020.
\method-B224 achieves an EAO of 0.328 on VOT2020 and 0.565 on VOT-STb2022, and \method-L378 achieves 0.337 and 0.600.
In the setting with relocation, \method-B224+ achieves 0.328 and 0.571, and \method-L378+ achieves 0.338 and 0.607.

\section{More Ablation Studies}
\label{sec:suppl-ablation}

As in \cref*{sec:exp-ablation}, the ablation studies are conducted on the B-224 variant, and the scores are reported without the window penalty.

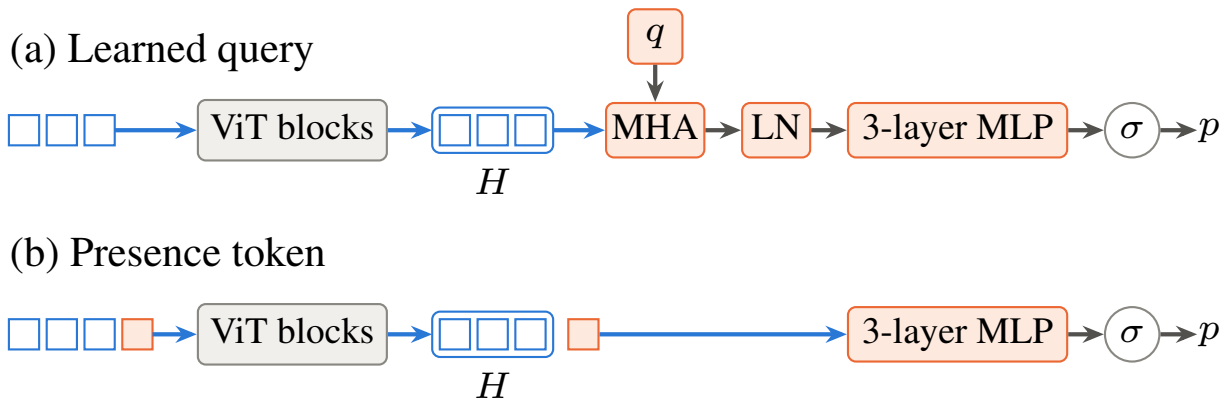
\begin{figure}[t]
\centering
\begin{tikzpicture}[
    font=\scriptsize,
    >={Stealth[length=4pt,width=3.2pt]},
    arrow/.style={->,thick,color=inkb},
    frz/.style={draw=axisc,fill=tempc,rounded corners=1.5pt,inner sep=2.4pt,align=center,text depth=1.5pt},
    trn/.style={draw=vastc,fill=trainc,rounded corners=1.5pt,inner sep=2.4pt,align=center,text depth=1.5pt},
    tokx/.style={draw=fovc,fill=white,minimum size=0.2cm,inner sep=0pt,line width=0.4pt},
    tokp/.style={draw=vastc,fill=trainc,minimum size=0.2cm,inner sep=0pt,line width=0.4pt},
    grp/.style={draw=fovc,rounded corners=1.5pt,line width=0.4pt},
    lab/.style={anchor=base,inner sep=0pt,text depth=0pt},
    panel/.style={anchor=base west,inner sep=0pt,font=\footnotesize},
]
\definecolor{fovc}{HTML}{2A78D6}
\definecolor{tempc}{HTML}{F0EFEC}
\definecolor{axisc}{HTML}{898781}
\definecolor{inkb}{HTML}{52514E}
\definecolor{vastc}{HTML}{EB6834}
\definecolor{trainc}{HTML}{FDE9DD}
\def\YA{1.35}%
\def\YB{0}%
\foreach \Y/\row in {\YA/a,\YB/b} {
  \foreach \tx in {0.1,0.35,0.6} { \node[tokx] at (\tx,\Y) {}; }
  \node[frz,minimum width=1.25cm,minimum height=0.4cm,inner sep=1pt] (vit\row) at (1.875,\Y) {ViT blocks};
  \draw[grp] (2.8,\Y-0.15) rectangle (3.6,\Y+0.15);
  \foreach \tx in {2.95,3.2,3.45} { \node[tokx] at (\tx,\Y) {}; }
  \node[lab] at (3.2,\Y-0.42) {$H$};
  \draw[arrow,color=fovc] (vit\row.east) -- (2.8,\Y);
  \node[trn,minimum width=1.45cm,minimum height=0.36cm,inner sep=1pt] (mlp\row) at (6.275,\Y) {3-layer MLP};
  \node[circle,draw=axisc,fill=white,inner sep=1.2pt,minimum size=0.36cm] (sig\row) at (7.43,\Y) {$\sigma$};
  \draw[arrow] (mlp\row.east) -- (sig\row.west);
  \node[anchor=west,inner sep=0pt] (p\row) at (7.86,\Y) {$p$};
  \draw[arrow] (sig\row.east) -- (p\row.west);
}
\node[tokp] at (0.85,\YB) {};
\draw[arrow,color=fovc] (0.7,\YA) -- (vita.west);
\draw[arrow,color=fovc] (0.95,\YB) -- (vitb.west);
\node[panel] at (0,\YA+0.45) {(a) Learned query};
\node[trn,minimum width=0.65cm,minimum height=0.36cm,inner sep=1pt] (mha) at (4.275,\YA) {MHA};
\node[trn,minimum width=0.45cm,minimum height=0.36cm,inner sep=1pt] (ln) at (5.075,\YA) {LN};
\node[trn,minimum size=0.36cm,inner sep=1pt] (q) at (4.275,\YA+0.62) {$q$};
\draw[arrow,color=fovc] (3.6,\YA) -- (mha.west);
\draw[arrow] (q.south) -- (mha.north);
\draw[arrow] (mha.east) -- (ln.west);
\draw[arrow] (ln.east) -- (mlpa.west);
\node[panel] at (0,\YB+0.45) {(b) Presence token};
\node[tokp] (pto) at (3.8,\YB) {};
\draw[arrow,color=fovc] (pto.east) -- (mlpb.west);
\end{tikzpicture}%
\caption{Presence head designs.
(a) Learned query: the learned query $q$ pools the normalized output tokens $H$ of the search region stream (\cref*{eq:presence}).
(b) Presence token: a learned token (orange) is appended to the search region stream, and the three-layer MLP is applied to its normalized output.}
\label{fig:suppl-head}
\end{figure}

\begin{table}[t]
\centering
\caption{Presence head designs of \cref{fig:suppl-head} in \method-B224, without the window penalty (SUC and P, \%).
The MACs and the FPS of the rows with relocation are averages over the frames of LaSOT.}
\label{tab:suppl-head}
\footnotesize
\setlength{\tabcolsep}{2.4pt}
\begin{tabular}{@{}llcccccc@{}}
\toprule
 & & \multicolumn{2}{c}{LaSOT} & \multicolumn{2}{c}{VastTrack} & & \\
\cmidrule(lr){3-4}\cmidrule(lr){5-6}
Presence head & Relocation & SUC & P & SUC & P & MACs (G) & FPS \\
\midrule
Presence token & without & 74.59 & 81.31 & \textbf{42.47} & \textbf{43.26} & 25.0 & 573 \\
Learned query & without & \textbf{74.74} & \textbf{81.49} & 42.14 & 42.98 & 25.2 & 591 \\
\midrule
Presence token & with & 75.85 & 82.77 & \textbf{43.03} & \textbf{43.93} & 25.7 & 557 \\
Learned query & with & \textbf{76.12} & \textbf{83.08} & 42.56 & 43.51 & 25.8 & 576 \\
\bottomrule
\end{tabular}
\end{table}

\paragraph{Presence Head Design.} In the MLP presence head of \method, a learned query attends to the search region tokens (\cref*{eq:presence}, \cref{fig:suppl-head}(a)).
We also evaluate a learned presence token appended to the search region stream and included in frame-wise causal attention in every ViT block (\cref{fig:suppl-head}(b)).
The three-layer MLP maps the output of this token to the presence score.
Both models are trained and evaluated with the same settings.
As shown in \cref{tab:suppl-head}, with the presence token, the SUC is 0.15\% lower on LaSOT and 0.33\% higher on VastTrack without relocation, and 0.27\% lower and 0.47\% higher with relocation.
In the setting without relocation, \method-B224 runs at 573\,fps (25.0\,G MACs) with the presence token and at 591\,fps (25.2\,G MACs) with the learned query.
Since the two designs achieve similar SUC and the speed is higher with the learned query, \method adopts the learned query.

\begin{table}[t]
\centering
\caption{Effect of the fixed-size buffer for online templates in \method-B224, without the window penalty (SUC and P, \%).
All confident frames: unbounded storage as in SPMTrack~\cite{spmtrack}.
Upd.: MACs of the template updates as a percentage of the MACs of tracking.}
\label{tab:suppl-buffer}
\footnotesize
\setlength{\tabcolsep}{2pt}
\begin{tabular}{@{}llcccccc@{}}
\toprule
 & & \multicolumn{3}{c}{LaSOT} & \multicolumn{3}{c}{VastTrack} \\
\cmidrule(lr){3-5}\cmidrule(lr){6-8}
Buffer & Relocation & SUC & P & Upd. & SUC & P & Upd. \\
\midrule
All confident frames & without & 74.63 & 81.35 & 15.07 & 42.11 & \textbf{43.09} & 8.37 \\
16 frames & without & \textbf{74.74} & \textbf{81.49} & 1.13 & \textbf{42.14} & 42.98 & 4.93 \\
\midrule
All confident frames & with & 75.89 & 82.75 & 15.22 & 42.39 & 43.37 & 8.41 \\
16 frames & with & \textbf{76.12} & \textbf{83.08} & 1.13 & \textbf{42.56} & \textbf{43.51} & 4.94 \\
\bottomrule
\end{tabular}
\end{table}

\paragraph{Fixed-Size Buffer for Online Templates.} \method selects the online templates from a buffer of 16 frames (\cref{sec:suppl-inference}).
We also evaluate \method-B224 with every confident frame stored, \ie, with unbounded storage as in SPMTrack~\cite{spmtrack}.
In this setting, each online template is cropped from the latest confident frame at or before index $p_k$ (\cref{eq:templates}).
As shown in \cref{tab:suppl-buffer}, with every confident frame stored, the SUC is 0.11\% lower on LaSOT and 0.03\% lower on VastTrack without relocation, and 0.23\% and 0.17\% lower with relocation.
When an online template $z_k$ changes, the streams $z_k$ to $z_3$ are re-encoded, since the later streams attend to $z_k$.
In the setting without relocation, the template updates of the variant that stores every confident frame require 15.07\% of the MACs of tracking on LaSOT and 8.37\% on VastTrack.
In the same setting, the template updates with the buffer of 16 frames require 1.13\% of the MACs of tracking on LaSOT and 4.93\% on VastTrack.

\end{document}